\documentclass{article}

\usepackage{microtype}
\usepackage{graphicx}
\usepackage{subcaption}
\usepackage{booktabs} 
\usepackage{xcolor}
\usepackage{enumitem}
\usepackage{placeins}
\setlist[itemize]{leftmargin=*,itemsep=0pt,topsep=2pt,parsep=0pt,partopsep=0pt}
\usepackage{hyperref}

\usepackage[preprint]{icml2026}
\usepackage{etoolbox}
\patchcmd{\printAffiliationsAndNotice}{Correspondence to:}{Contact:}{}{%
  \PackageError{prevision}{Could not set the contact label}{Check the ICML notice macro.}}
\newcommand{\papercontact}[2]{\icmlcorrespondingauthor{#1}{#2}}
\hypersetup{pdfsubject={Preprint: product-level world models for coding agents}}

\usepackage{amsmath}
\usepackage{amssymb}
\usepackage{mathtools}
\usepackage{amsthm}

\usepackage[capitalize,noabbrev]{cleveref}

\theoremstyle{plain}

\theoremstyle{definition}

\theoremstyle{remark}

\graphicspath{{Figs/}}

\icmltitlerunning{Product-Level World Models for Coding Agents}

\begin{document}

\twocolumn[
  \icmltitle{\texorpdfstring{Predict the Product, Not the Observation:\\ Product-Level World Models for Coding Agents}{Predict the Product, Not the Observation: Product-Level World Models for Coding Agents}}

  \begin{icmlauthorlist}
    \icmlauthor{Qingyao Li}{sjtu,youtu}
    \icmlauthor{Xinyi Dai}{youtu}
    \icmlauthor{Di Yin}{youtu}
    \icmlauthor{Xing Sun}{youtu}
    \icmlauthor{Weiwen Liu}{sjtu}
    \icmlauthor{Weinan Zhang}{sjtu}
    \icmlauthor{Yong Yu}{sjtu}
  \end{icmlauthorlist}

  \icmlaffiliation{sjtu}{Shanghai Jiao Tong University, Shanghai, China}
  \icmlaffiliation{youtu}{Tencent Youtu Lab, China}

  \papercontact{Qingyao Li}{ly890306@sjtu.edu.cn}
  \papercontact{Xinyi Dai}{xinyidai@tencent.com}

  \icmlkeywords{World Models, Coding Agents, Software Engineering Agents, Supervised Fine-Tuning, Machine Learning}

  \vskip 0.06in
  \begin{center}
    \small
    \textbf{Code:} \url{https://github.com/SIMONLQY/PreVision}\\
    \textbf{Dataset:} \url{https://huggingface.co/datasets/simonlqy/ProWM-Bench}
  \end{center}
  \vskip 0.14in
]

\printAffiliationsAndNotice{Work done during Qingyao Li's internship at Tencent Youtu Lab.}

\begin{abstract}
World models predict how an environment changes in response to actions, helping LLM agents plan and learn.
Existing agent world models mostly predict the next observation.
For coding agents, however, observations often fail to reflect meaningful changes in program behavior: an edit returns the same confirmation whether or not it fixes a bug, and local tests can disagree with official outcomes.
We argue that world models for coding agents should forecast the state of the product these agents build: whether the code passes official tests and how the rendered program behaves.
We propose PreVision, a training approach that internalizes product-level world modeling to guide action selection.
By writing verified product forecasts into the agent's reasoning at key decision points during training, PreVision teaches the agent to anticipate outcomes and act on its own predictions.
On ProWM-Bench, which evaluates agent and world-model ability on the same real repository tasks, PreVision improves trial-level task success over agent-only training by 10.4 percentage points on SWE-MM and 7.7 points on SWE-rebench V2 + ScaleSWE, while also improving product-level prediction.
These results show that learning to forecast product outcomes within the agent's reasoning translates world-model capability into better task completion.
\end{abstract}

\section{Introduction}
\label{sec:intro}

\begin{figure*}[t]
  \centering
  \includegraphics[width=\textwidth]{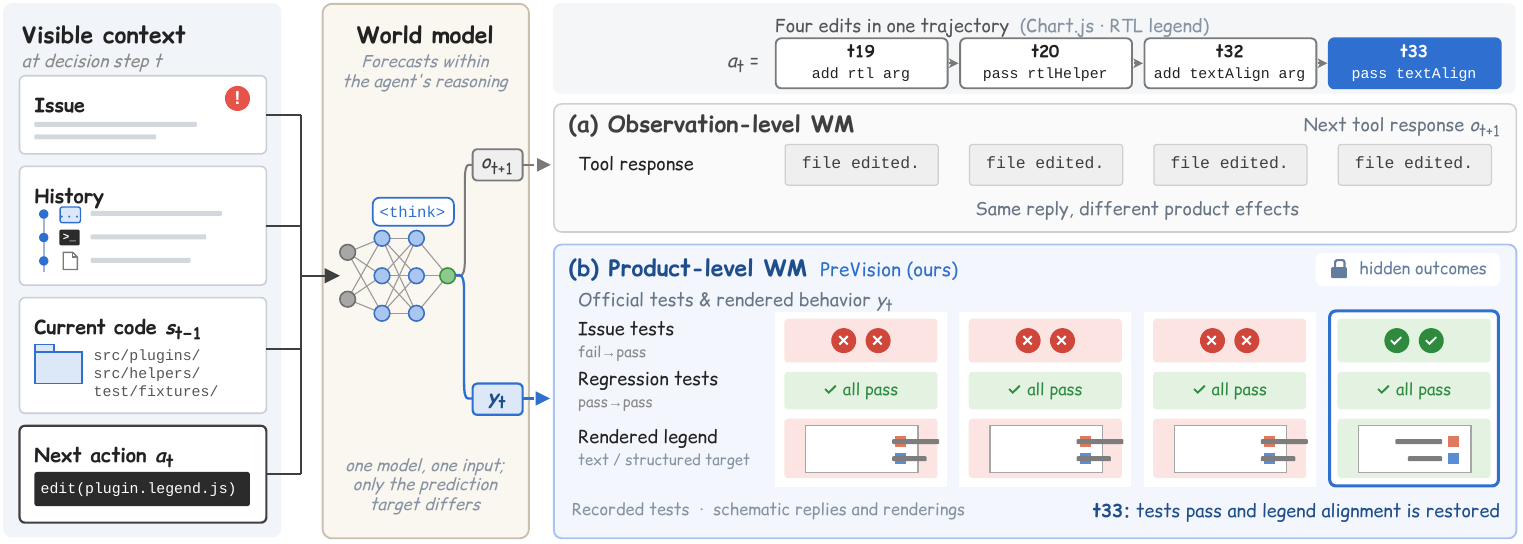}
  \caption{\textbf{Observation-level vs.\ product-level world models.} Four edits from one trajectory on a Chart.js issue. (a) An observation-level world model predicts the next tool response, which is the same ``file edited.'' for all four edits. (b) A product-level world model predicts the state of the code product: the hidden issue and regression tests and the rendered behavior. Only this target separates the final, correct edit from the three before it.}
  \label{fig:intro}
\end{figure*}

Large Language Models (LLMs) now act as software engineering agents: they resolve real repository issues by reading code, editing files and running commands in multi-turn loops of reasoning, action and observation~\citep{yao2023react,yang2024sweagent,wang2025openhands}, and they are judged by whether their final code passes hidden official tests~\citep{jimenez2024swebench,yang2025swebenchmm}. Growing attention has turned to equipping such agents with a world model. A world model describes how the environment changes in response to actions: given the current state and an action, it predicts the resulting state~\citep{ha2018worldmodels,hafner2025dreamer}. An agent equipped with one can anticipate the consequence of an action before committing to it, plan over imagined futures, or learn from simulated experience~\citep{hao2023rap,wang2024textsim}.

Recent work has brought world models into LLM agents in several ways. Separate world models simulate the next web page or screen at inference time so that the agent can choose among candidate actions~\citep{chae2025wma,gu2025webdreamer,luo2026vimo,zheng2026code2world}; learned world models replace real environments when collecting training trajectories, including for software engineering~\citep{fang2025webevolver,xiao2026webworld,li2025simia,sun2026sweworld}; and other methods train the agent itself to predict states as part of acting~\citep{qiao2024wkm,yu2025dynathink,chen2025spa,zhang2026earlyexperience}. For code, CWM~\citep{cwm2025} mid-trains on execution traces and agentic interactions. Together these results show that modeling environment dynamics can make agents better planners and learners. Across these approaches, however, world models typically predict the next observation: what the tool or the environment will return after the action.

Despite these advances, two questions remain open for coding agents. The first is what their world model should predict. For web and embodied agents, the next observation largely reveals how far the task has progressed: a new page or a new scene shows whether the action worked. For a coding agent this is rarely the case, because the task is not judged on what the tools return. Observations are only sparse and local probes of the code. As \cref{fig:intro}a shows, an edit returns the same ``file edited.'' whether it fixes the bug or not, and a local test may be outdated, depend on the environment, or not have been run at all; in our data, local test results contradict the official result on the current code at more than half of the points where a test had just been run. A world model that predicts the next observation, however accurately, can therefore still leave the agent wrong about whether its code is correct. The second question is how a world model's predictions can improve the agent's action selection. Existing work mostly mixes world-model data into training and expects the predictive knowledge to transfer to the agent~\citep{cwm2025,zhang2026earlyexperience}, or queries a separate world model at inference time~\citep{chae2025wma,gu2025webdreamer}. Mixing may help at a large scale, but it is implicit: the agent is not explicitly trained to forecast before it acts, and how world-model predictions should guide action selection remains largely unexplored.

This paper takes a different perspective: the world model of a coding agent should predict what the task is judged on, and it should do so inside the agent's own reasoning. A coding agent acts on code, but the task is not judged on the code text. It is judged on what the code does once it runs: whether the project's official tests pass and, for user-facing software, whether the rendered program behaves as the issue requires. We call the result the agent is building its \emph{product}, and the outcome of these checks on the current code its \emph{product state}. The product state is hidden from the agent until the episode ends, yet every important decision, whether to keep editing, what to check next and when to stop, depends on it rather than on the last tool output. We therefore propose product-level world models, which predict the product state after an action, the official test outcomes and the rendered behavior, instead of the next observation (\cref{fig:intro}b). For such a prediction to change what the agent does, it should be made by the agent itself before it acts, as part of its reasoning, rather than learned as an independent capability or supplied by an external model.

Building on this perspective, we propose PreVision, which teaches a coding agent to forecast the product state of its code at each key decision and to act on that forecast. PreVision works entirely at training time: it changes how the agent reasons, so that the agent itself predicts the hidden product state before it acts, and no module or extra step is added at inference. The forecasts it learns from are grounded in verified outcomes and written into the agent's own reasoning. Concretely, PreVision (i) selects key decision points in successful agent trajectories, after edits, after new feedback and before finishing, and obtains forecasts of the product state that are verified against the official tests and a render probe on the current code; (ii) writes each verified forecast into the agent's reasoning at that point, as a short first-person judgment of evidence, forecast and decision, keeping the original action; and (iii) trains the agent on these trajectories together with a small share of auxiliary world-model examples. To evaluate both abilities on the same tasks, we further build ProWM-Bench, which traces agent rollouts on real repository issues and records the official test outcomes and rendered output of every intermediate code state. Our contributions are summarized as follows:

\begin{itemize}
  \item We identify the prediction target as a central design choice for the world models of coding agents, and propose product-level world models that predict the official test outcomes and rendered behavior of the code instead of the next observation. We further build ProWM-Bench to evaluate product-level world modeling together with agent ability.
  \item We propose PreVision, a training approach that internalizes verified product-level forecasts into the agent's own reasoning, coupling world-model prediction with the agent's action selection without any inference-time module.
  \item We conduct extensive experiments on real repository issues, demonstrating the effectiveness of PreVision in improving both agent task completion and product-level prediction. Further comparisons and behavioral analyses reveal its advantages over observation-level forecasting, world-model data mixing and external world models, showing how internalized forecasts guide actions and reduce inference cost.
\end{itemize}

\section{Related Work}
\label{sec:related}

\textbf{World models for LLM agents.}
World models learn how an environment responds to actions so that an agent can plan or learn in imagination~\citep{ha2018worldmodels,hafner2025dreamer}. With LLMs, the model itself can play this role: it can simulate state changes in text~\citep{wang2024textsim} and support planning over its own reasoning~\citep{hao2023rap}. Recent agent work uses LLM world models in three ways. First, as \emph{inference-time simulators}: web agents predict the page after a candidate action and choose actions by these predictions~\citep{chae2025wma,gu2025webdreamer}, and GUI agents predict the next screen as text, images or renderable code~\citep{li2025mobileworldbench,luo2026vimo,zheng2026code2world}. Second, as \emph{learned environments for training}, which replace or augment real environments when collecting trajectories~\citep{fang2025webevolver,xiao2026webworld,li2025simia,zuo2026qwenagentworld}; SWE-World~\citep{sun2026sweworld} applies this to software engineering, replacing containerized execution with learned models that predict intermediate execution outcomes and final test feedback. Third, \emph{internalized into the policy}: the agent is trained to predict states or knowledge as part of acting, through world-knowledge models~\citep{qiao2024wkm}, joint state and action prediction~\citep{wang2025d2po}, simulation inside the reasoning trace~\citep{yu2025dynathink}, self-play transition modeling~\citep{chen2025spa}, or future states as implicit supervision~\citep{zhang2026earlyexperience}. For code, a related line teaches models to predict program execution~\citep{gu2024cruxeval,ni2024next,ding2024semcoder}, and CWM~\citep{cwm2025} mid-trains on execution traces and agentic interactions. Across these works, the prediction target is the next observation or the next execution state. We instead ask what a coding agent's world model should predict, and target the state of the code product as judged by the hidden official tests and by rendering.

\textbf{Training and verifying software engineering agents.}
Software engineering agents are evaluated on real repository issues~\citep{jimenez2024swebench,yang2025swebenchmm} and act through general agent frameworks~\citep{yao2023react,wang2024codeact,yang2024sweagent,wang2025openhands} or fixed pipelines~\citep{xia2024agentless}. Open models are improved mainly through better training data and environments~\citep{pan2025swegym,yang2025swesmith,jain2025r2egym,zeng2025skyworkswe,badertdinov2025swerebench} and reinforcement learning~\citep{wei2025swerl,yang2026kimidev}. Because the official tests are hidden, verification is central. General methods rely on self-feedback~\citep{shinn2023reflexion,madaan2023selfrefine}, generated tests~\citep{chen2023codet} or process reward models~\citep{lightman2024verify}. For software engineering agents, trained verifiers rank candidate patches~\citep{pan2025swegym,jain2025r2egym}, and execution-free reward models judge trajectories for test-time scaling and reinforcement learning~\citep{shum2026swerm}. Visual software adds a second criterion, the rendered result~\citep{yang2025swebenchmm,si2025design2code}, which tests often do not capture. These verifiers judge the agent from outside, after or between attempts. PreVision instead uses verification only during data construction and places the verified product forecast inside the agent's own reasoning, so the agent anticipates the hidden outcome before each decision without any extra model at inference.

\section{PreVision}
\label{sec:method}

\begin{figure*}[t]
  \centering
  \includegraphics[width=\textwidth]{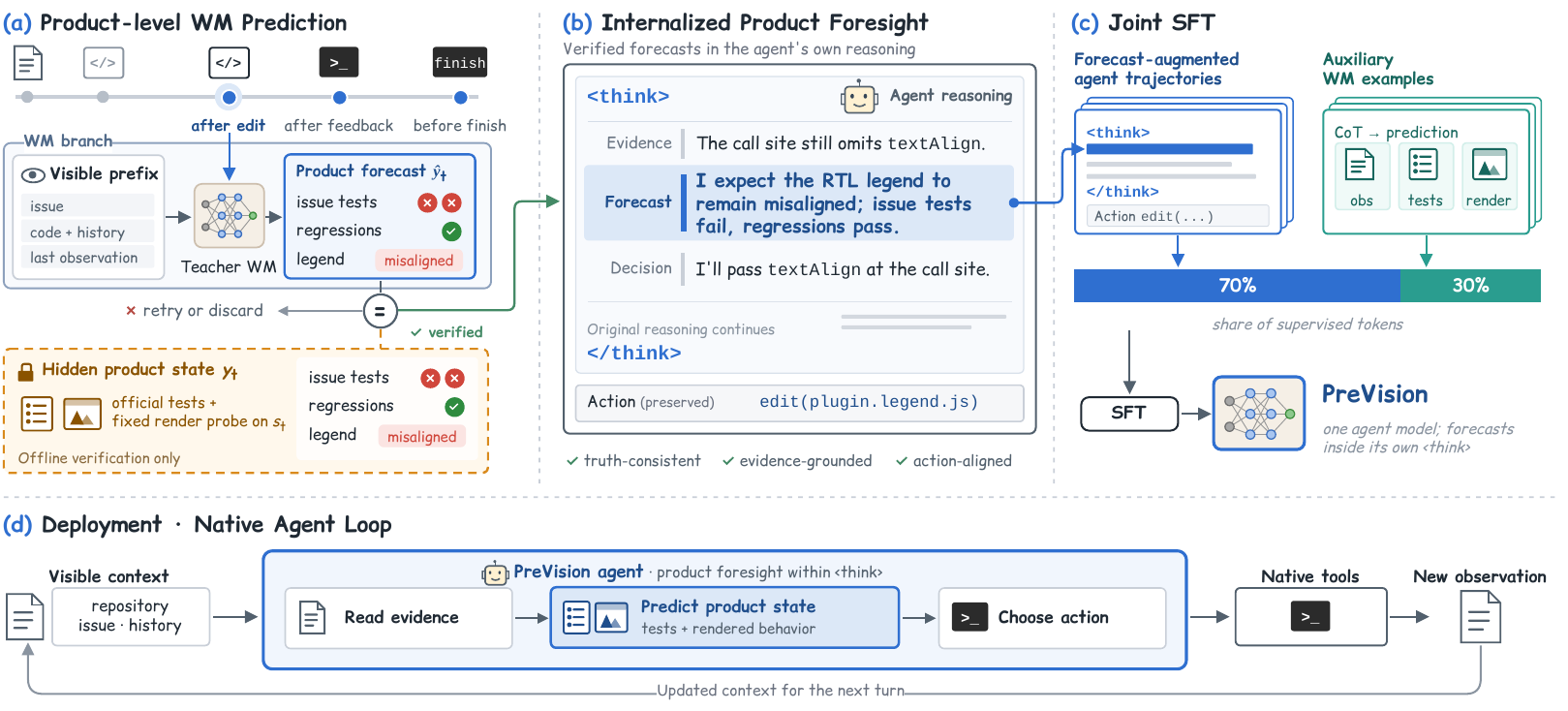}
  \caption{\textbf{Overview of PreVision.} (a) At each decision point, a teacher model forecasts the hidden product state from the agent's view; the forecast is kept only if it matches the ground truth from the official tests and a fixed render probe. (b) The verified forecast is written into the agent's reasoning as a first-person judgment (evidence, forecast, decision); the original action is kept. (c) Joint SFT on forecast-augmented trajectories and auxiliary WM examples (observation, tests and render). (d) At deployment the agent runs its native loop with no extra module.}
  \label{fig:method}
\end{figure*}

PreVision addresses two questions raised in \cref{sec:intro}: how to obtain product-level world-model predictions that are reliable, and how to make such predictions improve the agent's decisions (\cref{fig:method}). After defining the product-level target (\cref{sec:setup}), we obtain forecasts of the product state that are grounded in verified outcomes (\cref{sec:forecast}), place them in the agent's own reasoning at the moments it decides (\cref{sec:internalize}), and complement them with explicit world-model training (\cref{sec:training}).

\subsection{Product-Level World Models}
\label{sec:setup}

\textbf{Agent loop.} A coding agent solves an issue by interacting with a repository through tools. At step $t$, the agent has the visible context $h_t$, which contains the issue and the history of its reasoning, actions and observations, and the repository is in state $s_{t-1}$. The agent takes an action $a_t$ (e.g., an edit, a shell command, or finishing), the repository moves to $s_t$, and the tool returns an observation $o_{t+1}$. The episode is scored once at the end by hidden official tests.

\textbf{Observation-level target.} An observation-level world model predicts
\begin{equation}
  p_\phi(o_{t+1} \mid h_t, a_t),
\end{equation}
the target of existing agent world models. For a coding agent this target is weak in three ways. First, many actions return little information: an edit returns a confirmation that is the same whether or not it fixes the bug (\cref{fig:intro}a). Second, the agent only sees what it chooses to run; most steps are not followed by a test. Third, what it runs is often not the official check: local tests may be outdated, depend on the environment, or be rewritten by the official test patch. Predicting $o_{t+1}$ accurately therefore does not tell the agent whether its code is correct.

\textbf{Product-level target.} A product-level world model instead predicts the state of the product after the action,
\begin{equation}
  p_\phi\big(y(s_t) \mid h_t, a_t\big), \qquad y(s) = \big(y^{\text{test}}(s),\, y^{\text{render}}(s)\big),
\end{equation}
where $y(s)$ denotes the product state of a code state $s$, consisting of the two signals by which the product is judged:
\begin{itemize}
  \item \textbf{Official tests} $y^{\text{test}}(s)$: the outcome of the issue's hidden tests on $s$, i.e., which fail-to-pass tests now pass, whether any pass-to-pass test breaks, and hence whether the issue is resolved.
  \item \textbf{Rendered behavior} $y^{\text{render}}(s)$: the result of a fixed render probe on $s$. The probe builds the program, drives it through a public entry point with a fixed input and interaction, and records the rendered output (decision fields, text and DOM). Each probe is constructed so that its check fails on the original code and passes on the reference fix, the visual analogue of a fail-to-pass test.
\end{itemize}
Both components are hidden from the agent at inference time, but they can be computed for every intermediate code state in training by restoring it in a sandbox. The rendered behavior complements the tests: official tests can be tied to the internal API of the reference fix and can miss a visible change or a visual regression, while the probe checks what a user would see.

\subsection{Verified Product Forecasts}
\label{sec:forecast}

A forecast is only worth learning if it is correct, and only useful if it is made from what the agent can actually see. PreVision therefore produces forecasts from the agent's view and keeps only those that the hidden outcome confirms.

\textbf{Decision points.} We start from agent trajectories that solve their task under the official tests. A forecast matters most where the agent has to decide how to proceed, so in each trajectory we select decision points by a fixed rule: the turn after every edit (the product may have changed), the turn after every new local test or render observation (new evidence has arrived), the turn of the first edit (the end of exploration), and the turn that finishes the episode (\cref{fig:method}a). Let $\mathcal{D}$ denote the set of decision turns of a trajectory. At a decision turn $t \in \mathcal{D}$, the code is in state $s_{t-1}$ and its true product state is $y(s_{t-1})$.

\textbf{Forecast and verification.} At each decision turn, a teacher model forecasts the product state from the agent's view,
\begin{equation}
  \hat{y}_t \sim \pi_{\text{T}}\big(\cdot \mid h_t,\, q_t\big),
\end{equation}
where $h_t$ is the agent's context at that turn (the issue with its images, and all previous reasoning, actions and observations, including the file contents and command outputs the agent has seen) and $q_t$ is a product-state query that only specifies what to predict: whether the issue is resolved, whether none, some or all fail-to-pass tests pass, whether any pass-to-pass test breaks, and, for tasks with a render probe, how the page looks and whether it satisfies the issue. The query carries no outcome and no hidden test names, and the teacher cannot run tools. We accept $\hat{y}_t$ only if it agrees with $y(s_{t-1})$, comparing test fields exactly and render descriptions semantically; otherwise the teacher samples again, up to a fixed budget, and the point is dropped if no sample is correct. This rejection step makes every forecast in the training data correct, while each forecast is still derived from visible evidence rather than copied from the hidden result, so the agent learns to reach the right conclusion from what it can see. Points where local evidence and the official result disagree are kept in full, since there the forecast carries information that observations do not (\cref{app:data}).

\subsection{Internalizing Forecasts into Agent Reasoning}
\label{sec:internalize}

A verified forecast helps only if the agent uses it when it decides. Instead of training the forecast as a separate output, PreVision writes it into the agent's own reasoning at the turn where the decision is made (\cref{fig:method}b). Let a trajectory be $\tau = \big(x, (r_1, a_1, o_2), \dots, (r_T, a_T, o_{T+1})\big)$, where $x$ is the issue and $r_t$ the reasoning before action $a_t$. PreVision constructs
\begin{align}
  \tilde{\tau} &= \big(x, (\tilde{r}_1, a_1, o_2), \dots, (\tilde{r}_T, a_T, o_{T+1})\big), \\
  \tilde{r}_t &=
  \begin{cases}
    j_t \oplus r_t, & t \in \mathcal{D}', \\
    r_t, & \text{otherwise},
  \end{cases}
\end{align}
where $j_t$ is a judgment passage that verbalizes the verified forecast $\hat{y}_t$, $\oplus$ denotes concatenation, and $\mathcal{D}' \subseteq \mathcal{D}$ are the decision turns whose passage passes the acceptance checks below. Actions, observations and outcomes are unchanged; only the reasoning at decision turns gains a forecast that precedes and motivates the original action.

\textbf{Judgment passage.} Given $h_t$, $\hat{y}_t$, and the original reasoning $r_t$ and action $a_t$, the teacher writes $j_t$ as a short first-person passage with three parts.
\begin{itemize}
  \item \textbf{Evidence}: what the agent has just done or seen, citing concrete visible items such as a test name, an output line or an edited file, and whether this matches its previous expectation.
  \item \textbf{Forecast}: the verified product state in the agent's words: which hidden tests will pass or still fail and why, whether a regression is likely, and for render tasks what the page will show and whether the issue is satisfied.
  \item \textbf{Decision}: what to do next as a consequence, e.g., which file to change, what to run, or why to finish or not finish now.
\end{itemize}
This form serves two purposes. Writing the forecast in plain language, without JSON, field names or protocol terms, keeps it in the same space as the agent's thinking, so that forecasting becomes part of how the agent reasons rather than a separate task. Ending the passage with a decision ties the forecast to the action that follows, so that the model learns not only what the product state is but also how it should change what to do next.

\textbf{Acceptance checks.} Each passage must (i) agree with the verified forecast on the facts, (ii) cite evidence that is visible in $h_t$, and (iii) end in a decision consistent with $a_t$. Rule-based checks and LLM judges enforce these conditions, and a passage that fails is rewritten or not inserted (\cref{app:data}).

\subsection{Joint Training and Deployment}
\label{sec:training}

\textbf{Auxiliary world-model examples.} The judgment passages teach the agent to forecast in context, at the moments that matter for its decisions. They do not, however, train the agent to predict the full product state explicitly, and each passage concerns only one decision. PreVision therefore adds auxiliary world-model examples from the same tasks, covering the observation, the official tests and the rendered behavior (\cref{fig:method}c): given the state before an action and the action, the model reasons and then predicts one of these in a fixed format, verified against the recorded outcome. The two data types are complementary. The examples provide broad, explicit supervision of how code changes affect the product, and the passages teach when to use this knowledge and how to act on it; the examples alone improve prediction but not decisions (\cref{sec:q2}).

\textbf{Objective.} Let $\mathcal{D}_{\text{traj}}$ be the forecast-augmented trajectories and $\mathcal{D}_{\text{wm}}$ the world-model examples. We fine-tune the agent with the standard next-token loss on assistant tokens,
\begin{equation}
  \mathcal{L}(\theta) = - \sum_{(c,\, z) \in \mathcal{D}_{\text{traj}} \cup \mathcal{D}_{\text{wm}}} \;\sum_{i} \log p_\theta\big(z_i \mid c,\, z_{<i}\big),
\end{equation}
where $c$ is the context and $z$ the supervised tokens (reasoning, actions, or predictions). The two data types are mixed and trained in a single stage. The world-model examples are kept to a small share of the supervised tokens: explicit prediction ability saturates quickly, while a larger share dilutes the agent trajectories and reduces agent ability (\cref{sec:q2}).

\textbf{Deployment.} PreVision is a single agent model used in its standard loop (\cref{fig:method}d). It receives no hidden information and calls no external model or verifier. At each step it reads the evidence, forecasts the product state in its own reasoning, and chooses the next action; the forecast costs only the tokens of a short passage.

\section{Experiments}
\label{sec:experiments}

\subsection{Setup}
\label{sec:exp-setup}

\begin{table*}[t]
\caption{\textbf{Main results on ProWM-Bench.} Agent ability is the resolved rate over two attempts per task (trial) and the share of tasks solved in at least one attempt (task). WM ability is the cumulative product-level prediction: given the initial state and the public trajectory, predict the tool output text (Obs EM), whether the hidden official tests resolve the issue (Test Resolved) and the outcome of every official test (Test All-EM), and the rendered page's fields and DOM changes (Render Field-EM, DOM-$\Delta$F1). Gray rows are reference models without fine-tuning on our data. Bold / underline: best / second best among the trained variants.}
\label{tab:main}
\centering
\small
\setlength{\tabcolsep}{2.7pt}
\begin{tabular}{l cccc cccccccccc}
\toprule
& \multicolumn{4}{c}{Agent ability (resolved \%)} & \multicolumn{10}{c}{Product-level WM ability (\%)} \\
\cmidrule(lr){2-5}\cmidrule(lr){6-15}
& \multicolumn{2}{c}{SWE-MM} & \multicolumn{2}{c}{R+S} & \multicolumn{2}{c}{Obs EM} & \multicolumn{2}{c}{Test Resolved} & \multicolumn{2}{c}{Test All-EM} & \multicolumn{2}{c}{Render Field-EM} & \multicolumn{2}{c}{Render DOM-$\Delta$F1} \\
\cmidrule(lr){2-3}\cmidrule(lr){4-5}\cmidrule(lr){6-7}\cmidrule(lr){8-9}\cmidrule(lr){10-11}\cmidrule(lr){12-13}\cmidrule(lr){14-15}
Model & trial & task & trial & task & SWE & R+S & SWE & R+S & SWE & R+S & SWE & R+S & SWE & R+S \\
\midrule
\textcolor{gray}{Qwen3.8-Flash-Next} & \textcolor{gray}{78.1} & \textcolor{gray}{90.6} & \textcolor{gray}{80.2} & \textcolor{gray}{86.6} & \textcolor{gray}{15.7} & \textcolor{gray}{7.5} & \textcolor{gray}{77.0} & \textcolor{gray}{78.0} & \textcolor{gray}{75.1} & \textcolor{gray}{61.0} & \textcolor{gray}{63.5} & \textcolor{gray}{64.0} & \textcolor{gray}{48.6} & \textcolor{gray}{44.6} \\
\textcolor{gray}{DeepSeek-V4.1-Flash} & \textcolor{gray}{85.4} & \textcolor{gray}{89.6} & \textcolor{gray}{82.4} & \textcolor{gray}{87.1} & \textcolor{gray}{10.8} & \textcolor{gray}{14.5} & \textcolor{gray}{67.5} & \textcolor{gray}{60.0} & \textcolor{gray}{66.7} & \textcolor{gray}{51.0} & \textcolor{gray}{60.7} & \textcolor{gray}{54.0} & \textcolor{gray}{19.8} & \textcolor{gray}{15.4} \\
\textcolor{gray}{Kimi-K2.7-Code} & \textcolor{gray}{28.6} & \textcolor{gray}{41.7} & \textcolor{gray}{37.4} & \textcolor{gray}{43.6} & \textcolor{gray}{7.9} & \textcolor{gray}{6.0} & \textcolor{gray}{67.2} & \textcolor{gray}{57.5} & \textcolor{gray}{66.1} & \textcolor{gray}{49.5} & \textcolor{gray}{65.2} & \textcolor{gray}{71.0} & \textcolor{gray}{45.9} & \textcolor{gray}{49.6} \\
\textcolor{gray}{Kimi-K2.6} & \textcolor{gray}{25.0} & \textcolor{gray}{28.1} & \textcolor{gray}{34.2} & \textcolor{gray}{38.6} & \textcolor{gray}{9.5} & \textcolor{gray}{8.0} & \textcolor{gray}{72.4} & \textcolor{gray}{68.0} & \textcolor{gray}{71.3} & \textcolor{gray}{56.0} & \textcolor{gray}{62.7} & \textcolor{gray}{66.0} & \textcolor{gray}{41.4} & \textcolor{gray}{45.6} \\
\textcolor{gray}{Qwen3.8-27B} & \textcolor{gray}{42.2} & \textcolor{gray}{62.5} & \textcolor{gray}{58.9} & \textcolor{gray}{69.8} & \textcolor{gray}{8.1} & \textcolor{gray}{8.5} & \textcolor{gray}{79.4} & \textcolor{gray}{75.5} & \textcolor{gray}{77.2} & \textcolor{gray}{57.5} & \textcolor{gray}{66.6} & \textcolor{gray}{71.5} & \textcolor{gray}{47.2} & \textcolor{gray}{44.1} \\
\textcolor{gray}{Qwen3.6-27B} & \textcolor{gray}{18.2} & \textcolor{gray}{22.9} & \textcolor{gray}{31.7} & \textcolor{gray}{37.1} & \textcolor{gray}{6.5} & \textcolor{gray}{5.5} & \textcolor{gray}{63.7} & \textcolor{gray}{59.5} & \textcolor{gray}{61.5} & \textcolor{gray}{49.0} & \textcolor{gray}{55.2} & \textcolor{gray}{53.0} & \textcolor{gray}{30.7} & \textcolor{gray}{23.8} \\
\midrule
Agent-SFT & 54.7 & 71.9 & 56.9 & \underline{67.8} & 6.2 & \underline{6.5} & 75.1 & 69.5 & 72.9 & \underline{57.5} & \underline{68.8} & 64.5 & 27.6 & 35.6 \\
Obs-Think & 51.0 & 67.7 & 55.4 & \underline{67.8} & 5.2 & 4.5 & 57.2 & 59.5 & 55.3 & 47.5 & 34.5 & 27.0 & 26.5 & 16.5 \\
Struct-Forecast & \underline{55.7} & 69.8 & 50.5 & 62.9 & 6.0 & 4.5 & 46.6 & 45.5 & 45.0 & 35.5 & 40.1 & 28.5 & 14.5 & 14.3 \\
WM-Mix & 52.1 & \underline{74.0} & \underline{57.7} & 66.8 & \underline{7.6} & \textbf{7.5} & \textbf{78.0} & \underline{75.0} & \textbf{75.9} & \textbf{59.0} & 64.4 & \underline{68.5} & \underline{32.8} & \underline{42.3} \\
\midrule
\textbf{PreVision (ours)} & \textbf{65.1} & \textbf{79.2} & \textbf{64.6} & \textbf{74.8} & \textbf{7.9} & \textbf{7.5} & \underline{77.5} & \textbf{77.0} & \underline{75.6} & \textbf{59.0} & \textbf{70.2} & \textbf{71.0} & \textbf{35.0} & \textbf{45.9} \\
\bottomrule
\end{tabular}
\end{table*}

\textbf{Datasets.} \textbf{SWE-MM} consists of the 96 tasks in the development split of SWE-bench Multimodal~\citep{yang2025swebenchmm} for which a render probe could be built: JavaScript issues from five repositories whose fixes are often visible on screen. For training and cross-repository evaluation, we build a pool of 1,101 tasks from SWE-rebench V2~\citep{badertdinov2026swerebenchv2} and ScaleSWE~\citep{zhao2026scaleswe} in Python, JavaScript/TypeScript and PHP. Each task has a real issue, an executable environment, the reference fix, the official tests and an accepted render probe. We split the pool by repository into 899 training tasks and 202 test tasks from 35 unseen repositories, excluding the SWE-MM repositories from training. We call the test subset \textbf{SWE-rebench V2 + ScaleSWE} (\textbf{R+S} in tables and figures) after its two public sources: 56 tasks from SWE-rebench V2 and 146 from ScaleSWE. This name denotes the render-eligible evaluation subset under our repository split. SWE abbreviates SWE-MM in compact table headers.

\textbf{ProWM-Bench.}
\label{sec:prowm}
ProWM-Bench measures agent ability (the resolved rate on SWE-MM and SWE-rebench V2 + ScaleSWE) and product-level world-model ability on the same tasks. The latter requires the true product state of intermediate code, which we obtain in three steps.
\emph{(i) Tracing rollouts.} We run agents in OpenHands~\citep{wang2025openhands} and freeze the exact repository state before every action; the official tests and the render probe are then run on each frozen state in a separate container, so the checks never influence the agent.
\emph{(ii) Render probes.} For each issue, a probe drives the program through a public entry point with a fixed input in a headless browser and records the rendered page as text (decision fields, DOM, visible text). A probe is kept only if it fails on the original code, passes on the reference fix, is stable and passes automatic and visual checks (\cref{app:render-probes}).
\emph{(iii) Prediction tasks.} From the traced rollouts we sample 369 (SWE-MM) and 200 (SWE-rebench V2 + ScaleSWE) steps. Given the initial repository state and the public trajectory up to an action, the model predicts the tool output, the official test outcomes and the rendered output after the action, without tools (\cref{app:details}). We report exact match of the tool output (\textbf{Obs EM}), accuracy on whether the issue is resolved (\textbf{Test Resolved}), exact match on all official tests (\textbf{Test All-EM}), exact match on the probe's decision fields (\textbf{Render Field-EM}) and F1 of the predicted DOM changes (\textbf{Render DOM-$\Delta$F1}). The frozen benchmark, render probes, and scorer are released on Hugging Face,\footnote{\url{https://huggingface.co/datasets/simonlqy/ProWM-Bench}} and our training and evaluation code is released on GitHub.\footnote{\url{https://github.com/SIMONLQY/PreVision}}

\textbf{Baselines.} Our controlled baselines use the same agent trajectories and differ in how they incorporate world-model supervision.
\textbf{Agent-SFT} trains on the trajectories alone.
\textbf{Obs-Think} follows Dyna-Think~\citep{yu2025dynathink}: it uses the same 3,554 insertion points and the same first-person format as PreVision, but each passage forecasts the next tool observation from what the agent has seen, without hidden ground truth.
\textbf{Struct-Forecast} inserts a structured predict-then-check block before key actions.
\textbf{WM-Mix} follows CWM~\citep{cwm2025}: it mixes the same auxiliary WM examples into training at the same 30\% share, but adds no judgments to the trajectories.
\textbf{External-WM} keeps Agent-SFT and lets a separate world model write the same kind of judgment before every action at inference time, as in WMA and WebDreamer~\citep{chae2025wma,gu2025webdreamer}.
We also evaluate Qwen3.6-27B, Qwen3.8-27B and four frontier models---Qwen3.8-Flash-Next, DeepSeek-V4.1-Flash, Kimi-K2.7-Code and Kimi-K2.6---without fine-tuning on our data, to assess product-level prediction in existing models.

\textbf{Implementation details.} All trained variants are fine-tuned from Qwen3.6-27B with LoRA~\citep{hu2022lora} (rank 64 on all linear layers, peak learning rate $2.5\times10^{-4}$ with cosine decay, global batch 12, context up to 100k tokens) on the same 545 successful trajectories collected by Qwen3.8-27B on the training tasks; the variants differ in how world-model supervision is incorporated. All agents run in OpenHands with a 100k-token budget and temperature 0.7, with two attempts per task; we report trial-level and task-level (solved in at least one attempt) resolved rates. Reference models use their native reasoning and tool-call formats under the same evaluation budgets. More details are in \cref{app:details}.

\subsection{Main Results}
\label{sec:main-results}

\begin{figure}[t]
  \centering
  \includegraphics[width=\columnwidth]{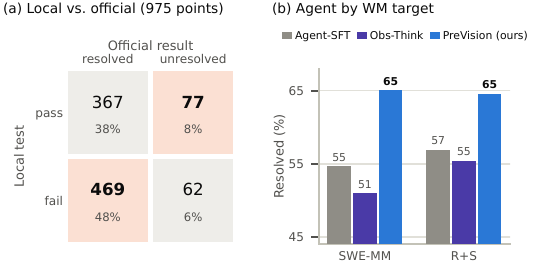}
  \caption{\textbf{Observations are a poor proxy for the product.} (a) At the 975 decision points that directly follow a local test run, the local result contradicts the hidden official result 56\% of the time. (b) With the same insertion points and passage format, forecasting the product state (PreVision) helps the agent, while forecasting the next observation (Obs-Think) does not.}
  \label{fig:local-official}
\end{figure}

\textbf{PreVision converts world-model supervision into agent ability.} As shown in \cref{tab:main}, PreVision improves the resolved rate over Agent-SFT by 10.4 / 7.7 points (trial) and 7.3 / 7.0 points (task) on SWE-MM / SWE-rebench V2 + ScaleSWE. This demonstrates that a product-level world model, written into the agent's reasoning as verified forecasts, translates into agent ability that transfers to unseen repositories. On the world-model side, PreVision leads on eight of the ten columns among the trained variants and is competitive with the frontier references: its Test Resolved scores are close to Qwen3.8-Flash-Next (77.5 / 77.0 vs.\ 77.0 / 78.0), with higher Render Field-EM (70.2 / 71.0 vs.\ 63.5 / 64.0).

\textbf{World-model ability alone does not make a strong agent.} Qwen3.8-27B is comparable to PreVision on most WM columns but a weaker agent on SWE-MM (42.2 vs.\ 65.1), and WM-Mix, trained on the same world-model examples, matches PreVision as a world model but not as an agent (52.1 / 57.7). Predicting the product when asked differs from using such predictions while acting (\cref{sec:q2}). Product-level prediction also remains challenging for the four frontier models: across the two datasets, Test All-EM ranges from 49.5 to 75.1\% and Render Field-EM from 54.0 to 71.0\%, leaving substantial room for improvement on ProWM-Bench.

\textbf{The prediction target matters.} Obs-Think, which writes forecasts at the same points and in the same format as PreVision but predicts the next observation, falls below Agent-SFT on both lanes (51.0 / 55.4 vs.\ 54.7 / 56.9), and Struct-Forecast does not improve consistently (55.7 / 50.5). What the world model predicts matters as much as whether it predicts (\cref{sec:q1}).

\subsection{Why Product-Level Prediction Matters for Coding Agents}
\label{sec:q1}

\textbf{Observations are a poor proxy for the official result.} To understand why forecasting the next observation does not help, we compare, at the 3,554 decision points of our training data, the most recent observation with the hidden official result of the code at that moment. \cref{fig:local-official}a shows the 975 points that directly follow a local test run.

At 56\% of these points the local result is the opposite of the official one: 469 local failures although the issue is already resolved, for example because the local test depends on the environment or is an old test that the official test patch rewrites, and 77 local passes although it is not resolved. At the other 2,579 points no test had just been run, and the latest observation is an edit confirmation, a file view or a search result. Overall, the next observation reflects the official result at only 12\% of the decision points, so even a perfect observation-level world model would leave the agent uncertain, or misled, at most steps.

\textbf{Forecasting the product, not the observation, improves the agent.} To test whether this matters for training, we compare Obs-Think and PreVision, whose inserted passages differ only in the prediction target (\cref{fig:local-official}b).

Obs-Think falls below Agent-SFT on both lanes, while PreVision is well above it; even without the auxiliary WM examples, product-level passages alone reach 57.3 / 59.9, which is 2.6 / 3.0 points above Agent-SFT and 6.3 / 4.5 points above Obs-Think. The prediction target, not the act of forecasting, determines whether forecasts help.

\subsection{How Should World Models Be Integrated with Coding Agents?}
\label{sec:q2}

\begin{figure}[t]
  \centering
  \includegraphics[width=\columnwidth]{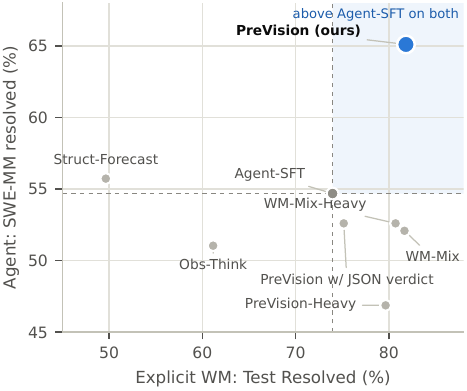}
  \caption{\textbf{WM ability does not transfer by itself.} Explicit WM ability (x) against agent ability (y) on SWE-MM for all trained variants. Only PreVision lies above Agent-SFT on both axes.}
  \label{fig:decouple}
\end{figure}

\begin{figure}[t]
  \centering
  \includegraphics[width=\columnwidth]{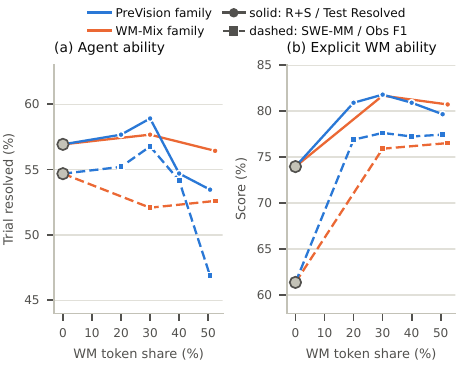}
  \caption{\textbf{Dose of WM examples.} Share of WM supervised tokens (x) against (a) agent ability and (b) explicit WM ability. PreVision family: judgments + WM examples; WM-Mix family: WM examples only. Dose 0 is Agent-SFT.}
  \label{fig:dose}
\end{figure}

\begin{figure*}[t]
  \centering
  \includegraphics[width=0.92\textwidth]{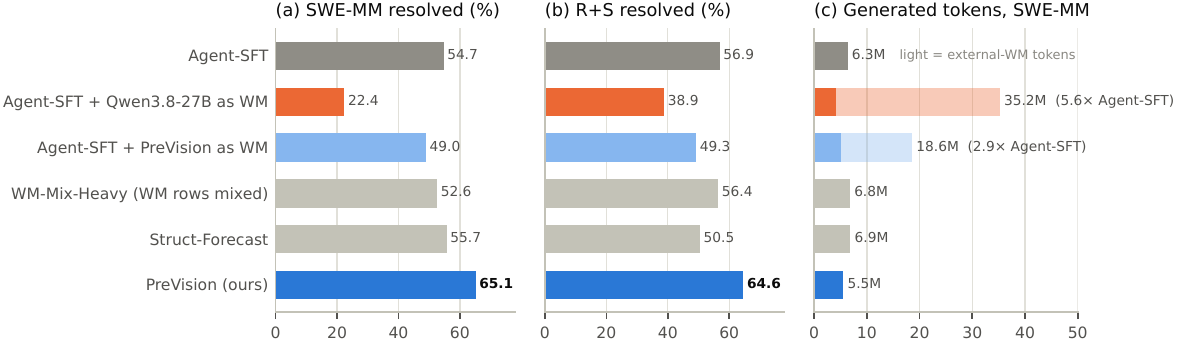}
  \caption{\textbf{Internalized vs.\ external world model.} (a, b) Resolved rate. (c) Tokens generated on SWE-MM; the light part is generated by the external world model.}
  \label{fig:external}
\end{figure*}

A product-level world model can enter the agent as separate training examples, as forecasts inside the trajectories, or as a separate model at inference time. We compare these options.

\textbf{Mixing WM examples gives WM ability but not agent ability.} To see whether explicit WM ability turns into agent ability by itself, we plot every trained variant by its WM ability (Test Resolved) and agent ability on SWE-MM (\cref{fig:decouple}).

Variants trained with WM examples (WM-Mix, WM-Mix-Heavy, PreVision-Heavy) all move to the right but none moves up, and the heavier ones move down. Variants that change the agent's reasoning without verified natural-language forecasts (Struct-Forecast, and PreVision with the forecasts written as JSON verdicts) stay near or below Agent-SFT on at least one axis. Only PreVision reaches the upper-right region: WM ability is useful to the agent only when the forecasts are part of its reasoning.

\textbf{A small share of WM examples is enough.} To find how much world-model data is needed, we vary the share of WM examples from 0 to about 50\% of the supervised tokens, with judgments in the trajectories (PreVision family) and without them (WM-Mix family); see \cref{fig:dose}.

Explicit WM ability saturates early: 20\% already reaches the level of the heaviest variants. Agent ability peaks at 20--30\% for the PreVision family and declines from 40\% on, falling below Agent-SFT, while the WM-Mix family is never clearly above Agent-SFT. The forecasts in the trajectories, not the volume of WM data, carry the agent gain.

\begin{figure}[t]
  \centering
  \includegraphics[width=\columnwidth]{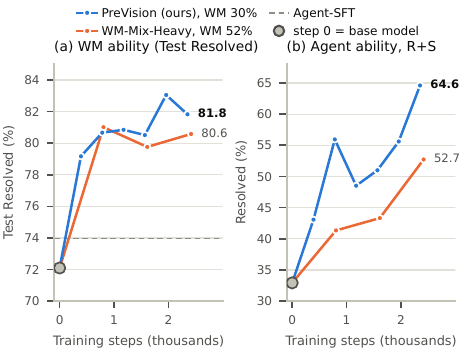}
  \caption{\textbf{Training dynamics.} (a) Explicit WM ability and (b) agent ability on R+S over training steps, for PreVision (30\% WM examples) and WM-Mix-Heavy (52\% WM examples). Step 0 is the base model.}
  \label{fig:dynamics}
\end{figure}

\textbf{An external world model hurts the agent.} To test whether the world model needs to be inside the agent, we keep Agent-SFT unchanged and let a separate model (Qwen3.8-27B or PreVision) write the same kind of judgment at the start of the agent's reasoning before every action (\cref{fig:external}).

With Qwen3.8-27B as the world model, the resolved rate falls from 54.7 to 22.4 on SWE-MM and from 56.9 to 38.9 on SWE-rebench V2 + ScaleSWE, while generation grows to 5.6$\times$; given judgments it did not produce, the agent often enters loops of re-checking and re-running. PreVision as the external world model also falls below Agent-SFT (49.0 / 49.3) at 2.9$\times$ the tokens, whereas the same forecasts internalized in PreVision give 65.1 / 64.6 with fewer tokens than Agent-SFT (5.5M vs.\ 6.3M). A forecast helps only when the agent produces it as part of its own decision.

\textbf{Internalized forecasts also make learning faster.} To compare how fast the two ways of adding world-model data build each ability, we evaluate checkpoints of PreVision and WM-Mix-Heavy every two epochs (\cref{fig:dynamics}).

Explicit WM ability saturates within the first epochs for both models. Agent ability grows faster for PreVision: it reaches 55.9\% on SWE-rebench V2 + ScaleSWE after 784 steps and 64.6\% after 2,352 steps, while WM-Mix-Heavy reaches 43.3\% after 1,612 steps and needs 3,224--4,030 steps to reach 55--56\%. Forecasts in the trajectories give a direct learning signal for decisions, which WM examples alone do not.

\subsection{How Does World-Model Training Improve Agent Behavior?}
\label{sec:mechanism}

\begin{figure}[t]
  \centering
  \includegraphics[width=\columnwidth]{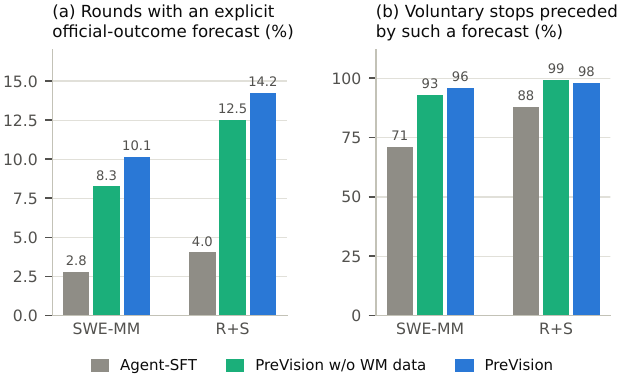}
  \caption{\textbf{The forecast appears at test time.} (a) Share of reasoning turns that explicitly forecast the official outcome. (b) Share of voluntary stops preceded by such a forecast.}
  \label{fig:forecast}
\end{figure}

\begin{table}[t]
\caption{\textbf{Behavior and cost at inference.} Per-episode averages over all evaluation attempts. Think: reasoning tokens; Runaway: episodes ended by a turn that hits the 32k-token limit. Vol.\ stop: episodes ended by the agent's own decision.}
\label{tab:behavior}
\centering
\small
\setlength{\tabcolsep}{1.9pt}
\begin{tabular}{l ccccc}
\toprule
& & Think / & Think / & Runaway & Vol.\ stop \\
Model & Turns & turn & episode & (\%) & (\%) \\
\midrule
\multicolumn{6}{l}{\emph{SWE-MM}} \\
Agent-SFT & 58.8 & 630 & 24.4k & 14.6 & 50.5 \\
PreVision w/o WM & 58.6 & 505 & 23.8k & 9.4 & 62.5 \\
PreVision & 64.3 & \textbf{356} & \textbf{19.0k} & \textbf{5.7} & \textbf{63.5} \\
\midrule
\multicolumn{6}{l}{\emph{R+S}} \\
Agent-SFT & 49.6 & 412 & 19.5k & 7.4 & 41.1 \\
PreVision w/o WM & 50.1 & 418 & 20.0k & 6.2 & 47.5 \\
PreVision & 50.9 & \textbf{284} & \textbf{14.9k} & \textbf{3.2} & \textbf{65.6} \\
\bottomrule
\end{tabular}
\end{table}

We trace how the internalized forecast changes the agent's behavior at inference: whether it forecasts, how the forecast affects the next action, and what it costs.

\textbf{PreVision forecasts before it acts.} An LLM judge, blind to the model, reads the start of every reasoning turn in the evaluation runs and marks whether it forecasts the hidden official outcome (``will pass'', ``still fails'', or none); see \cref{fig:forecast}.

PreVision forecasts in 10.1\% / 14.2\% of turns on SWE-MM / SWE-rebench V2 + ScaleSWE, about 3.5$\times$ as often as Agent-SFT (2.8\% / 4.0\%), and 96--98\% of its voluntary stops are preceded by a forecast, compared with 71\% / 88\% for Agent-SFT. The agent forecasts the product by itself, especially before stopping.

\textbf{The forecast steers the next action.} To test whether the forecast is used, we measure how often the next turn returns to editing code after a ``still fails'' forecast and after a ``will pass'' forecast.

After ``still fails'', PreVision edits 14.7 / 23.3 points more often than after ``will pass''; for Agent-SFT the difference is only 2.5 / 5.9 points. Its forecasts before stopping are not more accurate than those of Agent-SFT (68.1 / 75.5\% vs.\ 80.7 / 73.2\%), so the gain comes not from more accurate forecasts but from forecasting at the right moments and acting on the result.

\textbf{The forecast also lowers the cost.} We compare the turns, reasoning tokens, runaway episodes and voluntary stops of Agent-SFT, PreVision without WM data and PreVision (\cref{tab:behavior}).

PreVision takes a similar or slightly larger number of turns than Agent-SFT, but each turn uses 31--44\% fewer reasoning tokens, so the reasoning per episode drops by 22--24\%. We see three reasons. First, the forecast states the current product status in a few sentences, so the rest of the turn plans the next action instead of re-deriving whether the code works. Second, the forecast anchors the decision and breaks loops of re-examination: runaway episodes fall from 14.6\% to 5.7\% on SWE-MM and from 7.4\% to 3.2\% on SWE-rebench V2 + ScaleSWE. Third, more episodes end by the agent's own decision rather than by exhausting the budget (65.6\% vs.\ 41.1\% on SWE-rebench V2 + ScaleSWE), and these stops are more often correct (unresolved stops fall from 23.3\% / 25.8\% to 20.8\% / 19.9\%). 

\section{Conclusion}
\label{sec:conclusion}
We asked what a coding agent's world model should predict and how its predictions can improve the agent's decisions. Since observations say little about whether code is correct, we proposed product-level world models that predict the official test outcomes and rendered behavior of the code product, and PreVision, which internalizes such a world model by writing verified product forecasts into the agent's own reasoning. On ProWM-Bench, PreVision is the only approach that improves both world-model ability and agent ability, at lower inference cost; forecasting observations, mixing world-model data alone or consulting an external world model does not make a better agent.

\textbf{Limitations.} We study one base model and one teacher, and product-level supervision requires executable environments with official tests and render probes. Extending product-level world models to reinforcement learning and other software products is a natural next step.

\section*{Impact Statement}
This work aims to improve the reliability of coding agents by training them to anticipate the outcomes of their code changes. Such agents may support software development, but their forecasts and generated code can still be incorrect. Independent testing and human review remain necessary before deploying changes in real systems.

\FloatBarrier
\bibliography{references}

@inproceedings{chae2025wma,
  title     = {Web Agents with World Models: Learning and Leveraging Environment Dynamics in Web Navigation},
  author    = {Chae, Hyungjoo and Kim, Namyoung and Ong, Kai Tzu-iunn and Gwak, Minju and Song, Gwanwoo and Kim, Jihoon and Kim, Sunghwan and Lee, Dongha and Yeo, Jinyoung},
  booktitle = {International Conference on Learning Representations (ICLR)},
  year      = {2025}
}

@article{gu2025webdreamer,
  title   = {Is Your {LLM} Secretly a World Model of the Internet? {Model-Based} Planning for Web Agents},
  author  = {Gu, Yu and Zhang, Kai and Ning, Yuting and Zheng, Boyuan and Gou, Boyu and Xue, Tianci and Chang, Cheng and Srivastava, Sanjari and Xie, Yanan and Qi, Peng and Sun, Huan and Su, Yu},
  journal = {Transactions on Machine Learning Research},
  year    = {2025}
}

@article{yu2025dynathink,
  title   = {{Dyna-Think:} Synergizing Reasoning, Acting, and World Model Simulation in {AI} Agents},
  author  = {Yu, Xiao and Peng, Baolin and Xu, Ruize and Galley, Michel and Cheng, Hao and Nath, Suman and Gao, Jianfeng and Yu, Zhou},
  journal = {arXiv preprint arXiv:2506.00320},
  year    = {2025}
}

@inproceedings{fang2025webevolver,
  title     = {{WebEvolver:} Enhancing Web Agent {Self-Improvement} with Co-evolving World Model},
  author    = {Fang, Tianqing and Zhang, Hongming and Zhang, Zhisong and Ma, Kaixin and Yu, Wenhao and Mi, Haitao and Yu, Dong},
  booktitle = {Proceedings of the 2025 Conference on Empirical Methods in Natural Language Processing (EMNLP)},
  year      = {2025}
}

@inproceedings{qiao2024wkm,
  title     = {Agent Planning with World Knowledge Model},
  author    = {Qiao, Shuofei and Fang, Runnan and Zhang, Ningyu and Zhu, Yuqi and Chen, Xiang and Deng, Shumin and Jiang, Yong and Xie, Pengjun and Huang, Fei and Chen, Huajun},
  booktitle = {Advances in Neural Information Processing Systems (NeurIPS)},
  year      = {2024}
}

@inproceedings{wang2024textsim,
  title     = {Can Language Models Serve as {Text-Based} World Simulators?},
  author    = {Wang, Ruoyao and Todd, Graham and Xiao, Ziang and Yuan, Xingdi and C{\^o}t{\'e}, Marc-Alexandre and Clark, Peter and Jansen, Peter},
  booktitle = {Proceedings of the 62nd Annual Meeting of the Association for Computational Linguistics (Volume 2: Short Papers)},
  year      = {2024}
}

@inproceedings{zhang2026earlyexperience,
  title     = {Agent Learning via Early Experience},
  author    = {Zhang, Kai and Chen, Xiangchao and Liu, Bo and Xue, Tianci and Liao, Zeyi and Liu, Zhihan and Wang, Xiyao and Ning, Yuting and Chen, Zhaorun and Fu, Xiaohan and Xie, Jian and Sun, Yuxuan and Gou, Boyu and Qi, Qi and Meng, Zihang and others},
  booktitle = {International Conference on Machine Learning (ICML)},
  year      = {2026}
}

@inproceedings{wang2025d2po,
  title     = {World Modeling Makes a Better Planner: Dual Preference Optimization for Embodied Task Planning},
  author    = {Wang, Siyin and Fei, Zhaoye and Cheng, Qinyuan and Zhang, Shiduo and Cai, Panpan and Fu, Jinlan and Qiu, Xipeng},
  booktitle = {Proceedings of the 63rd Annual Meeting of the Association for Computational Linguistics (Volume 1: Long Papers)},
  year      = {2025}
}

@article{cwm2025,
  title   = {{CWM:} An {Open-Weights} {LLM} for Research on Code Generation with World Models},
  author  = {{FAIR CodeGen Team}},
  journal = {arXiv preprint arXiv:2510.02387},
  year    = {2025}
}

@inproceedings{gu2024cruxeval,
  title     = {{CRUXEval:} A Benchmark for Code Reasoning, Understanding and Execution},
  author    = {Gu, Alex and Rozi{\`e}re, Baptiste and Leather, Hugh and Solar-Lezama, Armando and Synnaeve, Gabriel and Wang, Sida I.},
  booktitle = {International Conference on Machine Learning (ICML)},
  year      = {2024}
}

@inproceedings{ni2024next,
  title     = {{NExT:} Teaching Large Language Models to Reason about Code Execution},
  author    = {Ni, Ansong and Allamanis, Miltiadis and Cohan, Arman and Deng, Yinlin and Shi, Kensen and Sutton, Charles and Yin, Pengcheng},
  booktitle = {International Conference on Machine Learning (ICML)},
  year      = {2024}
}

@inproceedings{ding2024semcoder,
  title     = {{SemCoder:} Training Code Language Models with Comprehensive Semantics Reasoning},
  author    = {Ding, Yangruibo and Peng, Jinjun and Min, Marcus J. and Kaiser, Gail and Yang, Junfeng and Ray, Baishakhi},
  booktitle = {Advances in Neural Information Processing Systems (NeurIPS)},
  year      = {2024}
}

@article{chen2025spa,
  title   = {Why Do {LLM} Agents Fail in Exploring New Environments? A {World-Modeling} Perspective},
  author  = {Chen, Shiqi and Zhu, Tongyao and Wang, Zian and Zhang, Jinghan and Wang, Kangrui and Zhou, Ruochen and Gao, Siyang and Xiao, Teng and Teh, Yee Whye and He, Junxian and Li, Manling},
  journal = {arXiv preprint arXiv:2510.15047},
  year    = {2025}
}

@article{sun2026sweworld,
  title   = {{SWE-World:} Building Software Engineering Agents in {Docker-Free} Environments},
  author  = {Sun, Shuang and Song, Huatong and Huang, Lisheng and Jiang, Jinhao and Le, Ran and Lv, Zhihao and Chen, Zongchao and Hu, Yiwen and Luo, Wenyang and Zhao, Wayne Xin and Song, Yang and Xu, Hongteng and Zhang, Tao and Wen, Ji-Rong},
  journal = {arXiv preprint arXiv:2602.03419},
  year    = {2026}
}

@article{li2025simia,
  title   = {Simulating Environments with Reasoning Models for Agent Training},
  author  = {Li, Yuetai and Inan, Huseyin A and Yue, Xiang and Chen, Wei-Ning and Wutschitz, Lukas and Kulkarni, Janardhan and Poovendran, Radha and Sim, Robert and Rajmohan, Saravan},
  journal = {arXiv preprint arXiv:2511.01824},
  year    = {2025}
}

@inproceedings{shum2026swerm,
  title     = {{SWE-RM:} Execution-free Feedback For Software Engineering Agents},
  author    = {Shum, KaShun and Hui, Binyuan and Chen, Jiawei and Zhang, Lei and W., X. and Yang, Jiaxi and Huang, Yuzhen and Lin, Junyang and He, Junxian},
  booktitle = {International Conference on Learning Representations (ICLR)},
  year      = {2026}
}

@article{zheng2026code2world,
  title   = {{Code2World:} A {GUI} World Model via Renderable Code Generation},
  author  = {Zheng, Yuhao and Zhong, Li'an and Wang, Yi and Dai, Rui and Liu, Kaikui and Chu, Xiangxiang and Lv, Linyuan and Torr, Philip and Lin, Kevin Qinghong},
  journal = {arXiv preprint arXiv:2602.09856},
  year    = {2026}
}

@article{li2025mobileworldbench,
  title   = {{MobileWorldBench:} Towards Semantic World Modeling For Mobile Agents},
  author  = {Li, Shufan and Kallidromitis, Konstantinos and Gokul, Akash and Kato, Yusuke and Kozuka, Kazuki and Grover, Aditya},
  journal = {arXiv preprint arXiv:2512.14014},
  year    = {2025}
}

@article{zuo2026qwenagentworld,
  title   = {{Qwen-AgentWorld:} Language World Models for General Agents},
  author  = {Zuo, Yuxin and Xiao, Zikai and Sheng, Li and Huang, Fei and Tu, Jianhong and Liu, Yuxuan and Tang, Tianyi and Hu, Xiaomeng and Su, Yang and Lan, Qingfeng and Liu, Yantao and Zhu, Qin and Zhang, Yinger and Yu, Bowen and Zhao, Haiquan and others},
  journal = {arXiv preprint arXiv:2606.24597},
  year    = {2026}
}

@inproceedings{jimenez2024swebench,
  title     = {{SWE-bench:} Can Language Models Resolve {Real-World} {GitHub} Issues?},
  author    = {Jimenez, Carlos E. and Yang, John and Wettig, Alexander and Yao, Shunyu and Pei, Kexin and Press, Ofir and Narasimhan, Karthik},
  booktitle = {International Conference on Learning Representations (ICLR)},
  year      = {2024}
}

@inproceedings{yang2025swebenchmm,
  title     = {{SWE-bench} Multimodal: Do {AI} Systems Generalize to Visual Software Domains?},
  author    = {Yang, John and Jimenez, Carlos E. and Zhang, Alex L. and Lieret, Kilian and Yang, Joyce and Wu, Xindi and Press, Ori and Muennighoff, Niklas and Synnaeve, Gabriel and Narasimhan, Karthik R. and Yang, Diyi and Wang, Sida I. and Press, Ofir},
  booktitle = {International Conference on Learning Representations (ICLR)},
  year      = {2025}
}

@inproceedings{yang2024sweagent,
  title     = {{SWE-agent:} {Agent-Computer} Interfaces Enable Automated Software Engineering},
  author    = {Yang, John and Jimenez, Carlos E. and Wettig, Alexander and Lieret, Kilian and Yao, Shunyu and Narasimhan, Karthik and Press, Ofir},
  booktitle = {Advances in Neural Information Processing Systems (NeurIPS)},
  year      = {2024}
}

@inproceedings{wang2025openhands,
  title     = {{OpenHands:} An Open Platform for {AI} Software Developers as Generalist Agents},
  author    = {Wang, Xingyao and Li, Boxuan and Song, Yufan and Xu, Frank F. and Tang, Xiangru and Zhuge, Mingchen and Pan, Jiayi and Song, Yueqi and Li, Bowen and Singh, Jaskirat and Tran, Hoang H. and Li, Fuqiang and Ma, Ren and Zheng, Mingzhang and Qian, Bill and others},
  booktitle = {International Conference on Learning Representations (ICLR)},
  year      = {2025}
}

@article{xia2024agentless,
  title   = {Agentless: Demystifying {LLM-based} Software Engineering Agents},
  author  = {Xia, Chunqiu Steven and Deng, Yinlin and Dunn, Soren and Zhang, Lingming},
  journal = {arXiv preprint arXiv:2407.01489},
  year    = {2024}
}

@inproceedings{pan2025swegym,
  title     = {Training Software Engineering Agents and Verifiers with {SWE-Gym}},
  author    = {Pan, Jiayi and Wang, Xingyao and Neubig, Graham and Jaitly, Navdeep and Ji, Heng and Suhr, Alane and Zhang, Yizhe},
  booktitle = {International Conference on Machine Learning (ICML)},
  year      = {2025}
}

@inproceedings{yang2025swesmith,
  title     = {{SWE-smith:} Scaling Data for Software Engineering Agents},
  author    = {Yang, John and Lieret, Kilian and Jimenez, Carlos E. and Wettig, Alexander and Khandpur, Kabir and Zhang, Yanzhe and Hui, Binyuan and Press, Ofir and Schmidt, Ludwig and Yang, Diyi},
  booktitle = {Advances in Neural Information Processing Systems (NeurIPS), Datasets and Benchmarks Track},
  year      = {2025}
}

@article{jain2025r2egym,
  title   = {{R2E-Gym:} Procedural Environments and Hybrid Verifiers for Scaling {Open-Weights} {SWE} Agents},
  author  = {Jain, Naman and Singh, Jaskirat and Shetty, Manish and Zheng, Liang and Sen, Koushik and Stoica, Ion},
  journal = {arXiv preprint arXiv:2504.07164},
  year    = {2025}
}

@inproceedings{badertdinov2025swerebench,
  title     = {{SWE-rebench:} An Automated Pipeline for Task Collection and Decontaminated Evaluation of Software Engineering Agents},
  author    = {Badertdinov, Ibragim and Golubev, Alexander and Nekrashevich, Maksim and Shevtsov, Anton and Karasik, Simon and Andriushchenko, Andrei and Trofimova, Maria and Litvintseva, Daria and Yangel, Boris},
  booktitle = {Advances in Neural Information Processing Systems (NeurIPS), Datasets and Benchmarks Track},
  year      = {2025}
}

@inproceedings{wei2025swerl,
  title     = {{SWE-RL:} Advancing {LLM} Reasoning via Reinforcement Learning on Open Software Evolution},
  author    = {Wei, Yuxiang and Duchenne, Olivier and Copet, Jade and Carbonneaux, Quentin and Zhang, Lingming and Fried, Daniel and Synnaeve, Gabriel and Singh, Rishabh and Wang, Sida I.},
  booktitle = {Advances in Neural Information Processing Systems (NeurIPS)},
  year      = {2025}
}

@article{zeng2025skyworkswe,
  title   = {{Skywork-SWE:} Unveiling Data Scaling Laws for Software Engineering in {LLMs}},
  author  = {Zeng, Liang and Li, Yongcong and Xiao, Yuzhen and Li, Changshi and Liu, Chris Yuhao and Yan, Rui and Wei, Tianwen and He, Jujie and Song, Xuchen and Liu, Yang and Zhou, Yahui},
  journal = {arXiv preprint arXiv:2506.19290},
  year    = {2025}
}

@inproceedings{hu2022lora,
  title     = {{LoRA:} {Low-Rank} Adaptation of Large Language Models},
  author    = {Hu, Edward J. and Shen, Yelong and Wallis, Phillip and Allen-Zhu, Zeyuan and Li, Yuanzhi and Wang, Shean and Wang, Lu and Chen, Weizhu},
  booktitle = {International Conference on Learning Representations (ICLR)},
  year      = {2022}
}

@inproceedings{lightman2024verify,
  title     = {Let's Verify Step by Step},
  author    = {Lightman, Hunter and Kosaraju, Vineet and Burda, Yura and Edwards, Harri and Baker, Bowen and Lee, Teddy and Leike, Jan and Schulman, John and Sutskever, Ilya and Cobbe, Karl},
  booktitle = {International Conference on Learning Representations (ICLR)},
  year      = {2024}
}

@inproceedings{shinn2023reflexion,
  title     = {Reflexion: Language Agents with Verbal Reinforcement Learning},
  author    = {Shinn, Noah and Cassano, Federico and Berman, Edward and Gopinath, Ashwin and Narasimhan, Karthik and Yao, Shunyu},
  booktitle = {Advances in Neural Information Processing Systems (NeurIPS)},
  year      = {2023}
}

@inproceedings{chen2023codet,
  title     = {{CodeT:} Code Generation with Generated Tests},
  author    = {Chen, Bei and Zhang, Fengji and Nguyen, Anh and Zan, Daoguang and Lin, Zeqi and Lou, Jian-Guang and Chen, Weizhu},
  booktitle = {International Conference on Learning Representations (ICLR)},
  year      = {2023}
}

@inproceedings{si2025design2code,
  title     = {{Design2Code:} Benchmarking Multimodal Code Generation for Automated {Front-End} Engineering},
  author    = {Si, Chenglei and Zhang, Yanzhe and Li, Ryan and Yang, Zhengyuan and Liu, Ruibo and Yang, Diyi},
  booktitle = {Proceedings of the 2025 Conference of the Nations of the Americas Chapter of the Association for Computational Linguistics (NAACL)},
  year      = {2025}
}

@article{ha2018worldmodels,
  title   = {World Models},
  author  = {Ha, David and Schmidhuber, J{\"u}rgen},
  journal = {arXiv preprint arXiv:1803.10122},
  year    = {2018}
}

@article{hafner2025dreamer,
  title   = {Mastering diverse control tasks through world models},
  author  = {Hafner, Danijar and Pasukonis, Jurgis and Ba, Jimmy and Lillicrap, Timothy},
  journal = {Nature},
  volume  = {640},
  pages   = {647--653},
  year    = {2025}
}

@inproceedings{hao2023rap,
  title     = {Reasoning with Language Model is Planning with World Model},
  author    = {Hao, Shibo and Gu, Yi and Ma, Haodi and Hong, Joshua and Wang, Zhen and Wang, Daisy and Hu, Zhiting},
  booktitle = {Proceedings of the 2023 Conference on Empirical Methods in Natural Language Processing (EMNLP)},
  year      = {2023}
}

@inproceedings{luo2026vimo,
  title     = {{ViMo:} A Generative Visual {GUI} World Model for App Agents},
  author    = {Luo, Dezhao and Tang, Bohan and Li, Kang and Papoudakis, Georgios and Song, Jifei and Gong, Shaogang and Hao, Jianye and Wang, Jun and Shao, Kun},
  booktitle = {International Conference on Learning Representations (ICLR)},
  year      = {2026}
}

@inproceedings{yang2026kimidev,
  title     = {{Kimi-Dev:} Agentless Training as Skill Prior for {SWE-Agents}},
  author    = {Yang, Zonghan and Wang, Shengjie and Fu, Kelin and He, Wenyang and Xiong, Weimin and Liu, Yibo and Miao, Yibo and Gao, Bofei and Wang, Yejie and Ma, Yingwei and Li, Yanhao and Liu, Yue and Hu, Zhenxing and Zhang, Kaitai and Wang, Shuyi and others},
  booktitle = {International Conference on Learning Representations (ICLR)},
  year      = {2026}
}

@inproceedings{yao2023react,
  title     = {{ReAct:} Synergizing Reasoning and Acting in Language Models},
  author    = {Yao, Shunyu and Zhao, Jeffrey and Yu, Dian and Du, Nan and Shafran, Izhak and Narasimhan, Karthik and Cao, Yuan},
  booktitle = {International Conference on Learning Representations (ICLR)},
  year      = {2023}
}

@inproceedings{wang2024codeact,
  title     = {Executable Code Actions Elicit Better {LLM} Agents},
  author    = {Wang, Xingyao and Chen, Yangyi and Yuan, Lifan and Zhang, Yizhe and Li, Yunzhu and Peng, Hao and Ji, Heng},
  booktitle = {International Conference on Machine Learning (ICML)},
  year      = {2024}
}

@inproceedings{madaan2023selfrefine,
  title     = {{Self-Refine:} Iterative Refinement with {Self-Feedback}},
  author    = {Madaan, Aman and Tandon, Niket and Gupta, Prakhar and Hallinan, Skyler and Gao, Luyu and Wiegreffe, Sarah and Alon, Uri and Dziri, Nouha and Prabhumoye, Shrimai and Yang, Yiming and Gupta, Shashank and Majumder, Bodhisattwa Prasad and Hermann, Katherine and Welleck, Sean and Yazdanbakhsh, Amir and others},
  booktitle = {Advances in Neural Information Processing Systems (NeurIPS)},
  year      = {2023}
}

@inproceedings{xiao2026webworld,
  title     = {{WebWorld:} A {Large-Scale} World Model for Web Agent Training},
  author    = {Xiao, Zikai and Tu, Jianhong and Zou, Chuhang and Zuo, Yuxin and Li, Zhi and Wang, Peng and Yu, Bowen and Huang, Fei and Lin, Junyang and Liu, Zuozhu},
  booktitle = {International Conference on Machine Learning (ICML)},
  year      = {2026}
}

@inproceedings{badertdinov2026swerebenchv2,
  title     = {{SWE-rebench} {V2:} Language-Agnostic {SWE} Task Collection at Scale},
  author    = {Badertdinov, Ibragim and Nekrashevich, Maksim and Shevtsov, Anton and Golubev, Alexander},
  booktitle = {International Conference on Machine Learning (ICML)},
  year      = {2026}
}

@article{zhao2026scaleswe,
  title   = {Immersion in the {GitHub} Universe: Scaling Coding Agents to Mastery},
  author  = {Zhao, Jiale and Chen, Guoxin and Meng, Fanzhe and Li, Minghao and Chen, Jie and Xu, Hui and Sun, Yongshuai and Zhao, Wayne Xin and Song, Ruihua and Zhang, Yuan and Wang, Peng and Chen, Cheng and Wen, Jirong and Jia, Kai},
  journal = {arXiv preprint arXiv:2602.09892},
  year    = {2026}
}
\bibliographystyle{icml2026}

\newpage
\appendix
\onecolumn

\section{Implementation Details}
\label{app:details}

\textbf{Training.} All trained variants start from Qwen3.6-27B with LoRA of rank 64 on all linear layers, a maximum sequence length of 100k tokens, global batch size 12, seed 42, 3\% linear warmup and cosine decay to zero from a peak learning rate of $2.5\times10^{-4}$, with a guard against loss divergence. Trajectories and world-model examples are shuffled together in a single training stage; the loss is applied to assistant tokens only.

\textbf{Teacher data.} The teacher Qwen3.8-27B runs in OpenHands with reasoning enabled on the training tasks. We keep trajectories that resolve the task under the official tests, contain no format errors and are not truncated, with at most two trajectories per task, and remove trajectories with pathological single turns (excessively long or repetitive reasoning). This leaves 545 trajectories (10.0M tokens).

\textbf{World-model example format.} Each example is built from a recorded transition of a teacher rollout. The pre-action state is summarized in the prompt, and the model reasons once and outputs a structured prediction for one of three targets (observation, official tests, rendered output); predictions are scored with the same scorer as the benchmark (\cref{app:data}).

\textbf{Agent evaluation.} Agents run in OpenHands with a total budget of 100k tokens per episode and at most 32k generated tokens per turn; a turn that reaches 32k tokens ends the episode. Sampling temperature is 0.7 and the number of turns is not limited. Each trial has a six-hour wallclock limit. The final code is scored by the official tests of each task. Reference models retain their native reasoning and tool-call formats; for DeepSeek-V4.1-Flash, the native reasoning-effort setting is 50 and historical reasoning is retained.

\textbf{World-model evaluation.} The model has no tools. For each item, the harness restores a sandbox to the initial state $s_0$ of the episode and reads fixed evidence from it without executing any code: up to three files touched by the target action (windows around the edited region, with an unexecuted text preview of the edit) and the repository diff. The prompt contains the issue (with its images), the complete public trajectory from $s_0$ up to the target action (tool calls and observations, without the agent's private reasoning; when it exceeds 40k characters, the last eight steps are kept in full and earlier observations are shortened), the target action, the product state at $s_0$, and this evidence. The three branches are predicted in separate requests. The observation branch predicts the tool output and the repository change; the test branch receives the official tests as opaque queries with their names withheld and predicts their outcomes and whether the issue is resolved; the render branch receives the list of decision fields and the screenshot at $s_0$ and predicts the rendered output. The model reasons once and outputs a single JSON object, with up to 32k output tokens. Answers that do not parse under the strict format are scored as wrong.

\section{PreVision Data Details}
\label{app:data}

\textbf{Forecast verification.} The teacher (Qwen3.8-27B) samples up to 16 forecasts per decision point and the first correct one is kept. Test fields are compared exactly; for render tasks, an LLM judge checks whether the predicted change, the issue condition and the description of the change agree with the probe output.

\textbf{Balancing.} Because successful trajectories spend most of their steps before the fix, ``still fails'' forecasts would dominate. We balance the two outcomes to about 55:45 by thinning early, consecutive edits, and keep every point of the following kinds: the local tests pass but the official result is not resolved; the local tests fail but the official result is resolved; the tests and the render probe disagree; and every point before finishing.

\textbf{Passage checks.} Facts are checked by rule-based extraction and an LLM judge, and the decision is checked against the action type and target of the turn. A failing passage is rewritten up to three times and otherwise not inserted. A final judge reads each modified trajectory as a whole and removes passages that are abrupt, repetitive or contradict their neighbors.

\textbf{Resulting data.} Applied to 545 trajectories, the procedure inserts 3,554 judgment passages and adds 0.78M supervised tokens.

\textbf{World-model examples.} Transitions are chosen so that the product changes in about half of them, which prevents the model from learning that nothing changes. The examples are generated by the teacher and kept only if the prediction matches the recorded outcome. The pool contains 1,302 observation, 1,214 test and 1,767 render examples; PreVision samples 42\% of each type, which gives 30\% of the supervised tokens.

\section{ProWM-Bench Construction}
\label{app:prowm}

\subsection{Issue-Specific Render Probe Construction}
\label{app:render-probes}

\textbf{Why one probe per issue?} A repository can expose many behaviors, each triggered by different inputs, configurations or interaction sequences. Rendering one default example for the entire repository may never exercise the behavior described by a particular issue: a chart can look correct under the default configuration while duplicating its legend after a specific update sequence. A screenshot of that default example therefore provides little evidence about whether the issue has been fixed. We construct one fixed executable scenario per issue that exercises the affected behavior through the repository's public interface. This turns rendering into an issue-relevant product measurement that can be repeated on the original code, the reference fix and intermediate agent edits. The probe adds a product-state target alongside the existing official tests; agent task success remains determined by those tests.

\textbf{What a probe specifies.} Each probe contains (i) an executable program with fixed inputs and interactions, together with any required repository build command; (ii) a predicate expressing whether the rendered behavior satisfies the issue; and (iii) the decision-relevant fields, declared volatile fields and browser viewport. The program loads the repository under test and exposes its actual output, such as an interactive chart, a web page or a rendered document. Headless Chrome, controlled by Playwright, captures a screenshot, DOM, accessibility tree, visible text and structured semantic state after the program signals readiness. Decision fields describe issue-relevant properties of this state. These fields and DOM changes form the text prediction targets; screenshots provide visual context and evidence rather than pixels that the world model must generate.

\textbf{Authoring the scenario.} An LLM author receives the issue description and available images, the reference fix, the official test patch and access to a disposable repository container. It can inspect source files, nearby tests and build metadata, and run bounded diagnostic commands to identify the public entry point and the inputs that trigger the issue. It then writes a candidate probe and predicate. Access to the reference fix and test setup is restricted to this offline construction stage: the accepted probe must measure behavior from executing the current code, and must not identify the revision by reading grading assets, searching for the fix in source text or hard-coding an expected answer. The probe's scenario and scoring fields are subsequently fixed for every evaluated model.

\textbf{Validation gates.} Candidates are checked in the following order, with inexpensive mechanical checks preceding model-based review:
\begin{enumerate}[leftmargin=*,itemsep=2pt,topsep=2pt]
  \item \textbf{Contract and execution.} Validate the specification, preserve the issue's input faithfully, and reject forbidden access to grading assets. Execute the scenario on the original and reference-fixed code. Execution evidence must tie the observed product to the repository under test; drawing a separate page that merely displays test verdicts or diagnostic values is insufficient.
  \item \textbf{Discrimination.} Require a change in the non-volatile product state and in at least one declared decision field. The predicate must evaluate to false on the original code and true on the reference fix, giving a render analogue of a fail-to-pass test. The fields must be defined in both captures.
  \item \textbf{Repeatability.} Repeat the original-state render and compare the semantic state after removing only the volatile fields declared in the specification. This avoids treating incidental timestamps or event-log fluctuations as evidence of a fix. The repeat count and gate result are retained with the candidate.
  \item \textbf{Issue and visual fidelity.} Model-based checks assess whether the scenario exercises the reported issue, the output is a natural product of the repository, and the original-to-fixed difference reflects the intended correction. Available issue screenshots provide additional evidence for reproducing the bug. A source-level difference or a changed counter alone does not establish that the intended product behavior was exercised.
\end{enumerate}
When recorded rollout states are available for construction, an additional robustness check replays the probe on sampled intermediate edits. The gate explicitly records a skip when no such states are sampled, as in the large training-pool construction runs. Build or execution failures encountered on intermediate code are retained as explicit outcomes; an unavailable render is not treated as a successful product state.

\textbf{Revision, review and publication.} Failed gates return their reasons and relevant captures to the author, which can revise the candidate within a fixed attempt budget. Tasks without an accepted probe are excluded with a recorded reason. For the trusted training and evaluation pool, accepted candidates undergo an additional natural-product review: publication requires at least two separate compatible audit reports with at least four judge evaluations in total, all passing. Reports must refer to the same probe specification and review policy; disagreement or inconsistent provenance prevents publication. We retain the accepted specification and its content hash, original and reference-fixed captures, predicate outcomes, gate records and review reports, making the acceptance decision traceable to executable evidence.

\textbf{Example: Chart.js \#8162.} This issue concerns a title and legend being rendered twice after plugin registration and a chart update. The probe creates a chart, registers plugins and calls the public update method, displaying the resulting chart and recording the number of plugin start-hook invocations. The accepted captures record \texttt{startCallCount} as 2 on the original code and 1 on the reference fix; the predicate requires it to equal 1. The rendered chart supplies the visual evidence for the duplicated title and legend. This example illustrates why a generic chart screenshot is insufficient: the probe must reproduce the particular interaction sequence that triggers the issue.

\subsection{Applying Probes to Agent Trajectories}
\label{app:render-tracing}

Once accepted, the same probe program, inputs, predicate and decision fields are reused across code states and agents. The collector first freezes the initial repository state and then selected action-result states, including repository changes, edits and builds. At each selected boundary, the synchronous work is to pause the task container, preserve the relevant writable-layer state and acknowledge the snapshot before the next action proceeds. Official tests and the fixed probe then run asynchronously in isolated containers restored from that snapshot. The results are linked to the corresponding trajectory step, and repeated identical snapshots can reuse the same product-state record. These hidden outcomes are stored as supervision and evaluation targets, without being inserted into the running agent's observations or subsequent model requests.

\section{Additional Results}
\label{app:results}

\subsection{All Trained Variants}
\label{app:all-variants}

\cref{tab:all-variants} reports every trained variant on the same metrics as \cref{tab:main}, including the dose variants of \cref{fig:dose} and the ablations discussed in \cref{sec:q2}. PreVision w/o WM data inserts the judgment passages but adds no world-model examples; PreVision w/ JSON verdicts writes the same verified forecasts as structured JSON verdicts instead of first-person prose; WM-Mix-Heavy mixes world-model examples at 52\% of the supervised tokens without judgments; PreVision-WM20, -WM40 and -Heavy change the share of world-model examples to 20\%, 40\% and 51\%.

\begin{table}[ht]
\caption{\textbf{All trained variants on ProWM-Bench.} Metrics as in \cref{tab:main}. Bold: best among the trained variants.}
\label{tab:all-variants}
\centering
\small
\setlength{\tabcolsep}{1.7pt}
\begin{tabular}{l cccc cccccccccc}
\toprule
& \multicolumn{4}{c}{Agent ability (resolved \%)} & \multicolumn{10}{c}{World-model ability (\%)} \\
\cmidrule(lr){2-5}\cmidrule(lr){6-15}
& \multicolumn{2}{c}{SWE-MM} & \multicolumn{2}{c}{R+S} & \multicolumn{2}{c}{Obs EM} & \multicolumn{2}{c}{Test Resolved} & \multicolumn{2}{c}{Test All-EM} & \multicolumn{2}{c}{Render Field-EM} & \multicolumn{2}{c}{Render DOM-$\Delta$F1} \\
\cmidrule(lr){2-3}\cmidrule(lr){4-5}\cmidrule(lr){6-7}\cmidrule(lr){8-9}\cmidrule(lr){10-11}\cmidrule(lr){12-13}\cmidrule(lr){14-15}
Model & trial & task & trial & task & SWE & R+S & SWE & R+S & SWE & R+S & SWE & R+S & SWE & R+S \\
\midrule
Agent-SFT & 54.7 & 71.9 & 56.9 & 67.8 & 6.2 & 6.5 & 75.1 & 69.5 & 72.9 & 57.5 & 68.8 & 64.5 & 27.6 & 35.6 \\
Obs-Think & 51.0 & 67.7 & 55.4 & 67.8 & 5.2 & 4.5 & 57.2 & 59.5 & 55.3 & 47.5 & 34.5 & 27.0 & 26.5 & 16.5 \\
Struct-Forecast & 55.7 & 69.8 & 50.5 & 62.9 & 6.0 & 4.5 & 46.6 & 45.5 & 45.0 & 35.5 & 40.1 & 28.5 & 14.5 & 14.3 \\
WM-Mix & 52.1 & 74.0 & 57.7 & 66.8 & 7.6 & 7.5 & 78.0 & 75.0 & \textbf{75.9} & 59.0 & 64.4 & 68.5 & 32.8 & 42.3 \\
WM-Mix-Heavy & 52.6 & 72.9 & 56.4 & 67.8 & 7.6 & 7.0 & 77.2 & 78.5 & 74.8 & 61.0 & 66.8 & 68.5 & 38.2 & \textbf{49.0} \\
\midrule
PreVision w/o WM data & 57.3 & 75.0 & 59.9 & 71.3 & 4.9 & 5.5 & 65.3 & 69.0 & 62.9 & 56.5 & 39.3 & 39.0 & 29.9 & 24.5 \\
PreVision w/ JSON verdicts & 52.6 & 68.8 & 56.7 & 67.8 & 5.4 & 5.5 & 70.5 & 66.5 & 68.3 & 55.0 & 57.9 & 60.5 & 33.6 & 39.2 \\
PreVision-WM20 & 55.2 & 71.9 & 57.7 & 70.8 & 7.6 & 7.0 & \textbf{78.3} & \textbf{80.0} & 75.6 & \textbf{63.0} & 68.5 & 65.5 & \textbf{42.6} & 35.6 \\
PreVision-WM40 & 54.2 & 70.8 & 54.7 & 66.3 & 7.9 & 7.5 & \textbf{78.3} & 74.5 & 75.1 & 58.0 & 67.4 & 68.5 & 37.5 & 37.8 \\
PreVision-Heavy & 46.9 & 65.6 & 53.5 & 65.8 & \textbf{8.7} & \textbf{8.5} & 77.5 & 76.0 & 74.2 & 59.0 & 68.2 & \textbf{71.0} & 37.2 & 44.0 \\
\textbf{PreVision (ours)} & \textbf{65.1} & \textbf{79.2} & \textbf{64.6} & \textbf{74.8} & 7.9 & 7.5 & 77.5 & 77.0 & 75.6 & 59.0 & \textbf{70.2} & \textbf{71.0} & 35.0 & 45.9 \\
\bottomrule
\end{tabular}
\end{table}

\subsection{Do Internalized Forecasts Steer the Decision? Counterfactual Flips}
\label{app:counterfactual}

\begin{figure}[ht]
  \centering
  \includegraphics[width=0.85\textwidth]{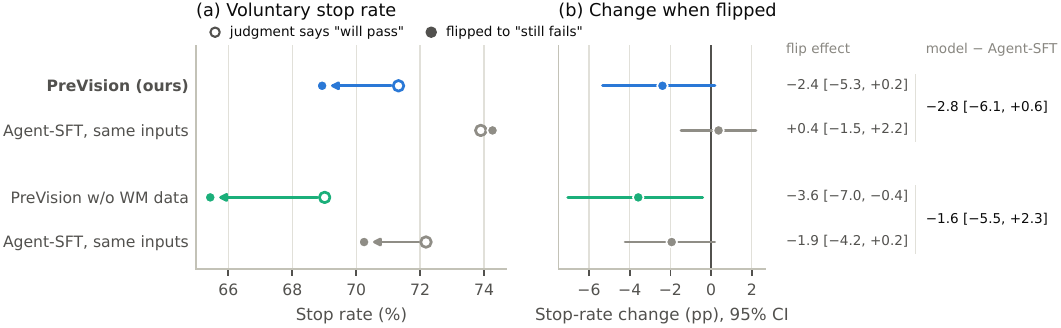}
  \caption{\textbf{Decision changes under counterfactual forecasts.} (a) Voluntary stop rate at pre-stop decision points when the opening judgment forecasts ``will pass'' (C1, hollow) and when the same judgment is flipped to ``still fails'' with the evidence unchanged (C2, filled). (b) The flip effect C2$-$C1 with 95\% point-bootstrap confidence intervals; the right column is the paired difference between the model and Agent-SFT on identical inputs.}
  \label{fig:counterfactual}
\end{figure}

\textbf{Setup.} \cref{sec:mechanism} shows that PreVision's forecasts precede its decisions and correlate with the next action. To isolate the effect of the forecast on the next decision, we intervene on the judgment passage. At pre-stop decision points of the evaluation trajectories, the teacher rewrites the passage that opens the turn into three versions, and the model continues the turn from each version with four samples: C0, the original passage; C1, the passage without its decision sentence; and C2, C1 with the forecast flipped from ``will pass'' to ``still fails'' while the evidence sentences are kept verbatim. The flip effect is the change in voluntary stop rate from C1 to C2. We use 136 points from PreVision and 142 points from PreVision w/o WM data, and let Agent-SFT continue exactly the same points and passages, so that the inputs are identical and only the weights differ.

\begin{table}[ht]
\caption{\textbf{Counterfactual flips at pre-stop decision points.} Voluntary stop rate (\%) under the original passage (C0), without the decision sentence (C1) and with the forecast flipped (C2); the flip effect is the point-level paired difference C2$-$C1 with a 95\% bootstrap interval over points.}
\label{tab:counterfactual}
\centering
\small
\begin{tabular}{llccccc}
\toprule
Points from & Continued by & $n$ & C0 & C1 & C2 & C2$-$C1 [95\% CI] \\
\midrule
PreVision & PreVision & 136 & 75.7 & 71.3 & 68.9 & $-$2.4 [$-$5.3, +0.2] \\
PreVision & Agent-SFT & 136 & 75.4 & 73.9 & 74.3 & +0.4 [$-$1.5, +2.2] \\
PreVision w/o WM data & PreVision w/o WM data & 142 & 71.3 & 69.0 & 65.4 & $-$3.6 [$-$7.0, $-$0.4] \\
PreVision w/o WM data & Agent-SFT & 142 & 72.0 & 72.2 & 70.2 & $-$1.9 [$-$4.2, +0.2] \\
\bottomrule
\end{tabular}
\end{table}

\textbf{Results.} Flipping the forecast lowers PreVision's stop rate by 2.4 points (\cref{fig:counterfactual}, \cref{tab:counterfactual}), compared with +0.4 for Agent-SFT on identical inputs; the paired difference is $-$2.8 [$-$6.1, +0.6]. For PreVision w/o WM data, the corresponding changes are $-$3.6 and $-$1.9. Removing the decision sentence alone (C1$-$C0) lowers the rate by 4.4 points for PreVision and 2.3 for PreVision w/o WM data. These results show a modest effect of the judgment passage on stopping, with clearer evidence for the decision sentence than for the forecast itself: PreVision's flip effect and its paired difference from Agent-SFT both have confidence intervals that include zero.

\end{document}